\documentclass[conference]{IEEEtran}
\IEEEoverridecommandlockouts
\usepackage{cite}
\usepackage{amsmath,amssymb,amsfonts,amsthm,bm}
\usepackage{graphicx,booktabs}
\usepackage{subfig}
\usepackage{diagbox}
\usepackage[hidelinks,hypertexnames=false]{hyperref}
\usepackage{textcomp}
\usepackage{xcolor}

\newcommand{\C}{\mathbb C}
\newcommand{\E}{\mathbb E}
\newcommand{\Nt}{N_{\mathrm t}}
\newcommand{\Nr}{N_{\mathrm r}}
\newcommand{\Np}{N_{\mathrm p}}
\newcommand{\Hb}{\bm H}
\newcommand{\Pb}{\bm P}
\newcommand{\Yb}{\bm Y}
\newcommand{\Nb}{\bm N}
\newcommand{\Gb}{\bm G}
\newcommand{\Ib}{\bm I}
\newcommand{\herm}{^{\mathsf H}}
\newcommand{\tr}{\operatorname{tr}}
\newcommand{\diag}{\operatorname{diag}}
\newcommand{\argmin}{\operatorname*{arg\,min}}
\newcommand{\argmax}{\operatorname*{arg\,max}}
\newtheorem{proposition}{Proposition}

\usepackage{fancyhdr}
\fancypagestyle{preprint}{
\fancyhf{}

\fancyfoot[C]{%
\parbox{\textwidth}{\centering\footnotesize
This work has been submitted to the IEEE for possible
publication. Copyright may be transferred without notice, after which this version may no longer be accessible.
}%
}
}

\begin{document}

\title{A Matched Filter Representation for Environment-Aware MIMO Channel Estimation}

\author{\IEEEauthorblockN{Md. Farhan Shadiq, Md Tawheedul Islam Bhuian, Kyoung-Don Kang}
\IEEEauthorblockA{\textit{School of Computing}\\
\textit{State University of New York at Binghamton}\\
Binghamton, USA\\
Email: \{mshadiq, mislambhuian, kang\}@binghamton.edu}}

\maketitle
\thispagestyle{preprint}

\begin{abstract}
Adaptive MIMO channel estimation can leverage environment-specific expert models, but deploying them requires accurately selecting the correct expert from noisy pilot observations. Existing neural expert-selection methods typically rely on least-squares (LS) pilot inputs, which can severely amplify noise at low signal-to-noise ratios (SNR) due to matrix inversion. In this paper, we propose matched-filter (MF) representation to devise an expert-selection method that bypasses pilot matrix inversion. We analyze the trade-off between LS and MF inputs, showing that MF features do not suffer from inversion-induced noise amplification while retaining structured cross-talk that neural networks can effectively process. Evaluations on standard 3GPP channels show that replacing LS with MF inputs increases expert selection accuracy at \(-10\text{~dB}\) SNR from \(53.2\%\) to \(99.8\%\). When integrated with downstream expert models, MF-based selection reduces channel estimation error by up to \(2.58\text{~dB}\) at low SNR, performing nearly as well as an oracle selector using true environment labels.
\end{abstract}


\section{Introduction}
Accurate channel state information (CSI) is essential for beamforming, signal
detection, and link adaptation in multiple-input multiple-output (MIMO) systems.
Learning-based estimators exploit propagation structure, but their performance
depends on the correspondence between training and deployment environments.
Variations in angular spread, multi-path structure, and line-of-sight (LOS)
strength motivate environment-specific estimators. Deploying these specialists
raises a practical challenge: determining which expert should process a
received observation for unknown propagation environment.

Mixture-of-experts (MoE) methods address adaptation through expert routing.
MoE-CE uses a learned router with top-$k$ expert activation
\cite{moece2025}, while PP-MoE combines physical indicators with CNN features
and uses soft routing during training and top-1 selection at inference
\cite{ppmoe2026}. ASR-DML investigates soft scenario routing for reconfigurable intelligent surface (RIS) channel
estimation in continuously varying propagation regions \cite{song2026asr}.
These methods establish the value of routing, but the representation supplied
to the selector remains an important design choice. Our focus is matched-filter (MF)-based 
selection among existing environment-specific estimators, with the selector
trained independently of the expert bank.

Score-based, diffusion, and flow-matching estimators learn channel priors and
combine them with pilot measurements
\cite{arvinte2023,zhou2025,fesl2024,zhang2026fm}. Recursive Flow further refines
estimation using pretrained flow priors \cite{jiang2026rcflow}. Environmental adaptation
can also use multiple priors: Jiang \emph{et al.} jointly infer expert identity
and reconstruct the channel using pretrained diffusion priors
\cite{jiang2026moedm}. MultiCE-Flow instead conditions estimation on multimodal
environmental information \cite{fan2026multice}. Our approach identifies the
environment from the known pilots and received signal, then runs the
selected frozen expert. This separates expert selection from estimation and
allows the selector to be used with different generative backbones.

We consider a closed-set setting in which an effective environment-specific
channel estimator is already available for each candidate propagation
environment. The receiver knows the pilot matrix but does not know which
environment generated the received observation. Its task is to identify that
environment from noisy pilot measurements and select the corresponding
estimator. 
Environment labels are available during training of the environment classifier but unavailable at inference.
Selection is restricted to the candidate experts. an incorrect decision can degrade the resulting channel estimate.

The central design question is whether an MF representation provides a more effective input for environment identification than a least-squares (LS) channel estimate.
{A representation optimized for channel estimation need not be optimal for environment classification. For a spatial MIMO pilot block, LS removes inter-pilot interference through inversion of the pilot Gram matrix, potentially amplifying noise when the pilots are nonorthogonal and poorly conditioned. In contrast, normalized MF avoids this inversion but retains a known linear mixing of the channel.} 
The key trade-off is therefore between noise amplification and channel mixing. For orthogonal pilots, normalized MF and LS coincide, whereas for known, full-column-rank pilots, the two representations are information-equivalent even when the pilots are nonorthogonal. Thus, any classification advantage of MF arises not from additional information but from how the available information is represented and exploited by the trained selector. 

\begin{figure}[h]
    \centering
    \includegraphics[width=\linewidth]{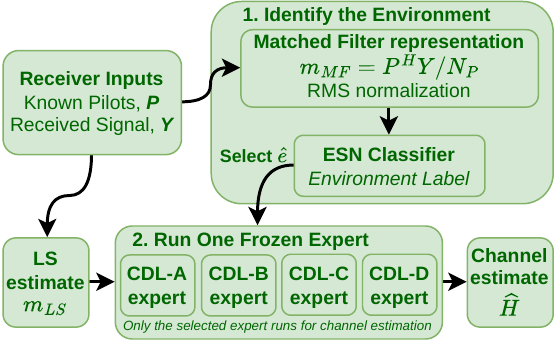}
    \caption{MF features identify the environment. The selected frozen expert uses the original pilot measurement.}
    \label{fig:expert-selection}
\end{figure}

In this work, we propose ESN, an MF-based Expert-Selection Network, as illustrated in Figure~\ref{fig:expert-selection}.
Unlike conventional approaches that use channel estimates for both expert selection and estimation, ESN uses an MF representation for environment identification while retaining LS-based inputs for channel estimation.
Specifically, an independently trained CNN classifies the propagation environment from a root mean square (RMS)-normalized MF representation and activates the corresponding frozen expert. This separation allows the selector to operate with different expert banks without requiring joint training or modifications to their estimation procedures.

Our main contributions are:
\begin{itemize}
    \item We develop ESN, an independently trained MF-based selector that identifies the propagation environment and activates a corresponding frozen channel-estimation expert, assuming a suitable expert is available for each candidate environment. The selector is independent of the expert architecture and can be paired with different estimator backbones.

    \item We characterize the MF--LS representation trade-off through conditional noise powers and finite-array second moments under nonorthogonal random QPSK pilots. We further establish their information equivalence for known full-column-rank pilots, showing that differences in classification performance reflect how the learned selector exploits the available information rather than differences in information content.

    \item We evaluate MF and LS representations across ESN, an adapted PP-MoE gate, and a transferred MoE-CE router using CDL-A/B/C/D channels. At $-10$~dB, MF improves ESN classification accuracy from 53.2\% to 99.8\%. Evaluations with frozen flow-matching, flow-matching-lite, and diffusion expert banks further quantify the impact of expert selection on channel-estimation performance.
\end{itemize}

\section{System Model}

\subsection{Pilot Observation}
Consider a MIMO channel $\Hb\in\C^{\Nt\times\Nr}$ observed via a known pilot
block $\Pb\in\C^{\Np\times\Nt}$. The received pilot matrix is
\begin{equation}
    \Yb=\Pb\Hb+\Nb,
    \label{eq:model}
\end{equation}
where $N_{ij}\overset{\mathrm{i.i.d.}}{\sim}\mathcal{CN}(0,\sigma^2)$, with noise variance $\sigma^2>0$ independent of the environment. Noise is independent of $(\Hb,\Pb,y)$, and pilots are independent of $(y,\Hb)$.
Each pilot column has energy $\Np$. We define $\Gb=\Pb\herm\Pb/\Np$.
LS requires full column rank.
With nominal SNR $\gamma_{\mathrm{dB}}$, $\sigma^2$ is parameterized as
$\sigma^2$ = $\Np\,(10^{-\gamma_{\mathrm{dB}}/10})$. For independent uniform
QPSK entries, averaging over pilots independent of the channel yields
\begin{equation}
    \frac{\E\|\Pb\Hb\|_F^2}{\E\|\Nb\|_F^2}
    =\frac{\E\|\Hb\|_F^2}{\Nr\sigma^2}.
\end{equation}

\subsection{Environment-Specific Estimators}
Let $y\in\{1,\ldots,K\}$ denote the propagation environment, with $\Hb\sim
    p(\Hb\mid y)$. Each expert, indexed by $e\in\{1,\ldots,K\}$, is associated with
the propagation environment labeled $y=e$ and implements the channel estimation
procedure
\begin{equation}
    \widehat{\Hb}_e=\mathcal A_e(\Pb,\Yb;g_{\theta_e}),
    \label{eq:expert}
\end{equation}
where $g_{\theta_e}$ is pretrained on channels from environment
$y=e$ and remains frozen during ESN training and inference.
To standardize experts trained under different amplitude conventions, inputs are converted to each expert's native scale and their outputs are mapped back to a common reference scale. This measurement-preserving conversion updates the underlying model and noise variance, distinguishing it from the unit-RMS normalization applied to the selector input.

\subsection{Selection Accuracy and Estimation Risk}
We measure the channel estimation error of expert $e$ for each channel
realization using NMSE, $L_e=\frac{\|\widehat{\Hb}_e-\Hb\|_F^2}{\|\Hb\|_F^2}$.
The {environment-label oracle} selects expert $e=y$. This reference differs
from the {best-expert oracle}, $e^\star=\argmin_e (L_e)$, which requires the
true channel and the outputs of all experts for each realization. For an expert
selector $\hat e=\pi_\phi(\Pb,\Yb)$,
the excess expected error relative to the environment-label oracle satisfies:
$
    \E (L_{\hat e})-\E (L_y) =\Pr(\hat e\ne y)\, \E (L_{\hat e}-L_y\mid\hat e\ne
    y),
$
which shows that selection accuracy alone does not
determine channel estimation performance. The resulting error
also depends on which environments are misclassified and the
estimation cost of each incorrect selection.
The decision that minimizes conditional channel estimation risk is
\begin{equation}
\hat e_{\mathrm{risk}}=\argmin_e\E[L_e\mid\Pb,\Yb],
\end{equation}
whereas environment classification selects the label maximizing
$p(y=e\mid\Pb,\Yb)$. We adopt supervised environment classification as a
practical surrogate when the experts reliably specialize in their respective
environments, and evaluate channel estimation performance separately.

\section{Matched-Filter-Based Expert Selection Framework}
\subsection{Representations and Information Equivalence}
For a full-column-rank pilot matrix, the LS estimate and normalized MF
representation are defined as
\begin{align}
    \bm m_{\mathrm{LS}} & =(\Pb\herm\Pb)^{-1}\Pb\herm\Yb
    =\Hb+(\Pb\herm\Pb)^{-1}\Pb\herm\Nb,\label{eq:ls}     \\
    \bm m_{\mathrm{MF}} & =\frac{1}{\Np}\Pb\herm\Yb
    =\Gb\Hb+\frac{1}{\Np}\Pb\herm\Nb.\label{eq:mf}
\end{align}
For square invertible pilots, LS is $\Pb^{-1}\Yb$. If $\Gb=\Ib$, MF and LS coincide, giving identical decisions under identical preprocessing and classifier parameters.

\begin{proposition}[Sufficiency and information equivalence]
    \label{prop:suff}
    Under equation \eqref{eq:model} and the stated assumptions, conditional on $\Pb$,
    $\Pb\herm\Yb$ is sufficient for inference of both the channel and the
    environment. If $\Pb$ has full column rank, the relation
    $\bm m_{\mathrm{MF}}=\Gb\bm m_{\mathrm{LS}}$ is invertible. Hence,
    the optimal environment classifiers based on $(\Pb,\bm m_{\mathrm{MF}})$
    and $(\Pb,\bm m_{\mathrm{LS}})$ achieve the same Bayes error.
\end{proposition}
\begin{proof}
    Fix a pilot realization $\Pb$. The conditional likelihood is
    \begin{equation}
        p(\Yb\mid\Hb,\Pb)=(\pi\sigma^2)^{-\Np\Nr}
        \exp\!\left(-\frac{\|\Yb-\Pb\Hb\|_F^2}{\sigma^2}\right). \nonumber
    \end{equation}
    We define $\bm T=\Pb\herm\Yb$. Expanding the squared residual yields
    \begin{align}
        \|\Yb-\Pb\Hb\|_F^2
        ={} & \|\Yb\|_F^2-2\Re\tr(\Hb\herm\bm T)
            +\tr(\Hb\herm\Pb\herm\Pb\Hb). \nonumber
    \end{align}
    The likelihood factors as $p(\Yb\mid\Hb,\Pb)=a(\Yb)b(\bm T,\Hb,\Pb)$,
    where
    \begin{align}
        a(\Yb)           & =(\pi\sigma^2)^{-\Np\Nr}
        \exp\!\left(-\frac{\|\Yb\|_F^2}{\sigma^2}\right), \nonumber \\
        b(\bm T,\Hb,\Pb) & =\exp\!\left(
        \frac{2\Re\tr(\Hb\herm\bm T)
                -\tr(\Hb\herm\Pb\herm\Pb\Hb)}{\sigma^2}\right).\nonumber
    \end{align}
    The factor $a(\Yb)$ is independent of $\Hb$, and the remaining dependence
    on $\Yb$ is only through $\bm T$. The factorization criterion establishes that $\bm T$ is sufficient for $\Hb$, conditional on $\Pb$.

    Let $y$ denote the propagation environment and let $\mu_y$ denote the
    conditional distribution of $\Hb$ given $y$. Independence of the pilots from
    $(y,\Hb)$ gives
    \begin{align}
        p(\Yb\mid y,\Pb)
         & =\int p(\Yb\mid\Hb,\Pb)\,d\mu_y(\Hb) \nonumber \\
         & =a(\Yb)\int b(\bm T,\Hb,\Pb)\,d\mu_y(\Hb). \nonumber
    \end{align}
    The integral depends on $\Yb$ only through $\bm T$, while $a(\Yb)$
    is independent of $y$. Hence, $\bm T$ is also sufficient for environment
    inference conditional on $\Pb$.
    Finally, full column rank makes $\Gb$ positive definite, and
    $\bm m_{\mathrm{MF}}=\Gb\bm m_{\mathrm{LS}},
        \bm m_{\mathrm{LS}}=\Gb^{-1}\bm m_{\mathrm{MF}}.$
    Conditional on $\Pb$, either representation can therefore be recovered exactly
    from the other. Every classifier based on one representation has an equivalent
    classifier based on the other with identical decisions and error probability.
    Taking the minimum over all classifiers establishes equality of their Bayes
    errors.
\end{proof}

For nonzero $\bm X$, define $\mathcal N(\bm X)=\bm X/\operatorname{RMS}(\bm
    X)$, where $\operatorname{RMS}(\bm X)=\|\bm X\|_F/\sqrt{\Nt\Nr}$. For a fixed
full-rank pilot matrix, positive homogeneity gives $ \mathcal N(\bm
    m_{\mathrm{MF}}) =\mathcal N\bigl(\Gb\mathcal N(\bm m_{\mathrm{LS}})\bigr)$,
and $\mathcal N(\bm m_{\mathrm{LS}}) =\mathcal N\bigl(\Gb^{-1}\mathcal N(\bm
    m_{\mathrm{MF}})\bigr). $
Thus the normalized representations are equivalent to each other. The
performance of a finite-capacity CNN trained on finite data can depend on the
inputs. So an empirical MF advantage indicates greater suitability for the
evaluated learning pipeline, rather than additional information relative to LS.

\subsection{Conditional Noise Power}
\begin{proposition}[Noise--interference trade-off]
    \label{prop:noise}
    For a fixed full-column-rank pilot matrix with column energy $\Np$, the
    noise covariances for each receive column are
    \begin{equation}
        \bm C_{\mathrm{LS}}=\sigma^2(\Pb\herm\Pb)^{-1},\qquad
        \bm C_{\mathrm{MF}}=\frac{\sigma^2}{\Np}\Gb. \nonumber
    \end{equation}
    The average noise power per channel entry satisfies
    \begin{align}
         & \bar\rho_{\mathrm{MF}} =\frac{\sigma^2}{\Np}, \quad
        \bar\rho_{\mathrm{LS}} =\frac{\sigma^2}{\Nt}
        \tr[(\Pb\herm\Pb)^{-1}] \nonumber
        =\kappa(\Pb)\frac{\sigma^2}{\Np},\label{eq:amp}        \\
         & \kappa(\Pb) =\frac{1}{\Nt}\tr(\Gb^{-1})\ge1. \nonumber
    \end{align}
    Equality holds if and only if $\Gb=\Ib$. In addition to noise, the MF
    representation contains the cross-talk term $(\Gb-\Ib)\Hb$, which is
    deterministic conditional on $\Pb$ and the channel.
\end{proposition}
\begin{proof}
    Fix $\Pb$, and let $\bm n$ denote a receive column of $\Nb$. Then
    \begin{equation}
        \E[\bm n\mid\Pb]=\bm0,\qquad
        \E[\bm n\bm n\herm\mid\Pb]=\sigma^2\bm I_{\Np}. \nonumber
    \end{equation}
    The corresponding LS and MF noise vectors are
    \begin{equation}
        \bm w_{\mathrm{LS}}=(\Pb\herm\Pb)^{-1}\Pb\herm\bm n,
        \qquad
        \bm w_{\mathrm{MF}}=\frac{1}{\Np}\Pb\herm\bm n. \nonumber
    \end{equation}
    Covariance transformation for a deterministic linear map gives
    \begin{align}
        \bm C_{\mathrm{LS}}
         & =\sigma^2(\Pb\herm\Pb)^{-1}\Pb\herm\Pb
        (\Pb\herm\Pb)^{-1}\nonumber
        =\sigma^2(\Pb\herm\Pb)^{-1},              \\
        \bm C_{\mathrm{MF}}
         & =\frac{\sigma^2}{\Np^2}\Pb\herm\Pb
        =\frac{\sigma^2}{\Np}\Gb. \nonumber
    \end{align}
    Each pilot column has squared norm $\Np$; hence, $G_{ii}=1$ and
    $\tr(\Gb)=\Nt$. Thus,
    \begin{align}
        \bar\rho_{\mathrm{MF}}
         & =\frac{1}{\Nt}\tr(\bm C_{\mathrm{MF}})=\frac{\sigma^2}{\Np}, \nonumber \\
        \bar\rho_{\mathrm{LS}}
         & =\frac{1}{\Nt}\tr(\bm C_{\mathrm{LS}})
        =\frac{\sigma^2}{\Np}\frac{1}{\Nt}\tr(\Gb^{-1}). \nonumber
    \end{align}
    Let $\lambda_1,\ldots,\lambda_{\Nt}>0$ denote the eigenvalues of
    $\Gb$. Since $\sum_i\lambda_i=\Nt$, Cauchy-Schwarz gives
    \begin{align}
        \Nt^2
         & =\left(\sum_{i=1}^{\Nt}\sqrt{\lambda_i}
        \frac{1}{\sqrt{\lambda_i}}\right)^2 \le\left(\sum_{i=1}^{\Nt}\lambda_i\right)
        \left(\sum_{i=1}^{\Nt}\lambda_i^{-1}\right). \nonumber
    \end{align}
    Dividing by $\Nt^2$ establishes $\kappa(\Pb)\ge1$. Equality holds
    if and only if all eigenvalues are equal. Their sum implies
    $\lambda_i=1$ for every $i$, equivalent to $\Gb=\Ib$ because
    $\Gb$ is Hermitian. Finally,
    \begin{equation}
        \bm m_{\mathrm{MF}}-\Hb=(\Gb-\Ib)\Hb+\frac{1}{\Np}\Pb\herm\Nb. \nonumber
    \end{equation}
    where the first term is deterministic conditional on $(\Pb,\Hb)$ and represents
    inter-pilot cross-talk.
\end{proof}

LS amplifies noise along small-singular-value directions, and MF avoids
inversion but retains cross-talk. These noise powers alone order neither
classification accuracy nor total estimation error, which also depend on
channel structure, preprocessing, and the trained expert selector.

\subsection{Exact Random-QPSK Second Moments}
To quantify MF cross-talk, we consider independent, uniformly distributed
unit-modulus QPSK pilot entries, with the pilot matrix independent of the
channel. The following result averages over the unconditioned pilot ensemble
and does not require every realization to be invertible. We define the
transmit-side second-moment matrix as $\bm R=\E[\Hb\Hb\herm]/\Nr$ and let $\bm
    U=\Gb-\Ib$. We assume $0<\E\|\Hb\|_F^2<\infty$.

\begin{proposition}[Finite-array cross-talk]
    \label{prop:moment}
    For any deterministic matrix $\bm A\in\C^{\Nt\times\Nt}$,
    \begin{equation}
        \E_{\Pb}[\bm U\bm A\bm U]
        =\frac{1}{\Np}\diag\!\left(\tr(\bm A)\bm1-\diag(\bm A)\right).
        \label{eq:moment}
    \end{equation}
    Consequently,
    \begin{align}
        \bm R_{\mathrm{MF}}
         & =\frac{1}{\Nr}\E[\bm m_{\mathrm{MF}}\bm m_{\mathrm{MF}}\herm]
        \nonumber                                                        \\
         & =\bm R+\frac{1}{\Np}\diag\!\left(
        \tr(\bm R)\bm1-\diag(\bm R)\right)
        +\frac{\sigma^2}{\Np}\Ib,
        \label{eq:mfsecond}
        \\
        \frac{\E\|\bm U\Hb\|_F^2}{\E\|\Hb\|_F^2}
         & =\frac{\Nt-1}{\Np}.
         \label{eq:leak}
    \end{align}
\end{proposition}
\begin{proof}
    We denote $p_{ti}$ for the $(t,i)$th pilot entry. Independent uniform
    unit-modulus QPSK entries satisfy
    \begin{equation}
        \E[p_{ti}]=0,\qquad \E[p_{ti}^{\,2}]=0,\qquad |p_{ti}|^2=1. \nonumber
    \end{equation}
    Consequently, $U_{ii}=0$ identically, whereas, for $i\ne j$,
    \begin{equation}
        U_{ij}=\frac{1}{\Np}\sum_{t=1}^{\Np}p_{ti}^{*}p_{tj},
        \qquad \E[U_{ij}]=0. \nonumber
    \end{equation}
    For $i\ne j$ and $k\ne\ell$,
    \begin{equation}
        \E[U_{ij}U_{k\ell}]
        =\frac{1}{\Np^2}\sum_{t=1}^{\Np}\sum_{s=1}^{\Np}
        \E[p_{ti}^{*}p_{tj}p_{sk}^{*}p_{s\ell}]. \nonumber
    \end{equation}
    When $t\ne s$, row independence and the zero means make the summand
    zero. For $t=s$, independence across columns implies that a nonzero
    expectation requires every column index to occur at least twice.
    Under $i\ne j$ and $k\ne\ell$, only two pairings satisfy this condition.
    The pairing $i=\ell$, $j=k$ gives expectation one. The pairing
    $i=k$, $j=\ell$ gives
    $\E[(p_{ti}^{*})^2]\E[p_{tj}^{\,2}]=0$. Therefore,
    \begin{equation}
        \E[U_{ij}U_{k\ell}]=\frac{1}{\Np}\delta_{i\ell}\delta_{jk},
        \qquad i\ne j,\quad k\ne\ell,
         \nonumber
        \label{eq:qpsk_pairing}
    \end{equation}
    where $\delta_{ab}$ is the Kronecker delta. For any deterministic $\bm A$,
    \begin{align}
        \bigl[\E(\bm U\bm A\bm U)\bigr]_{i\ell}
         & =\sum_{j\ne i}\sum_{k\ne\ell}A_{jk}
        \E[U_{ij}U_{k\ell}]\nonumber
        =\frac{\delta_{i\ell}}{\Np}\sum_{j\ne i}A_{jj}.
    \end{align}
    This proves \eqref{eq:moment}. Now, let $\bm W=\Pb\herm\Nb/\Np$, so that $\bm m_{\mathrm{MF}}=(\Ib+\bm
        U)\Hb+\bm W$. Since the noise is independent and has zero mean, the signal--noise cross terms have zero expectation. Independence of $\Pb$ and
    $\Hb$ gives
    \begin{align}
        \bm R_{\mathrm{MF}}
         & =\E_{\Pb}[(\Ib+\bm U)\bm R(\Ib+\bm U)]
        +\frac{1}{\Nr}\E[\bm W\bm W\herm]\nonumber \\
         & =\bm R+\E_{\Pb}[\bm U\bm R\bm U]
        +\frac{\sigma^2}{\Np}\Ib.
         \nonumber
    \end{align}
    Here, we used $\E_{\Pb}[\bm U]=\bm0$ and $\frac{1}{\Nr}\E[\bm W\bm W\herm\mid\Pb] =\frac{\sigma^2}{\Np}\Gb$, $\E_{\Pb}[\Gb]=\Ib$.
    Applying \eqref{eq:moment} with $\bm A=\bm R$ establishes
    \eqref{eq:mfsecond}. Finally, since $\bm U$ is Hermitian,
    \begin{align}
        \E\|\bm U\Hb\|_F^2
         & =\Nr\tr\!\left(\E_{\Pb}[\bm U\bm R\bm U]\right)\nonumber
        =\frac{\Nr}{\Np}\sum_{i=1}^{\Nt}
        \bigl(\tr(\bm R)-R_{ii}\bigr)\nonumber                      \\
         & =\frac{\Nr(\Nt-1)}{\Np}\tr(\bm R).\nonumber
    \end{align}
    Dividing by $\E\|\Hb\|_F^2=\Nr\tr(\bm R)>0$ proves \eqref{eq:leak}.
\end{proof}

Equation~\eqref{eq:mfsecond} shows that random-pilot cross-talk adds a diagonal
correction to the channel second moment. These formulas apply before RMS
normalization and do not prove better classification accuracy. This correction
is a scaled identity only when all transmit antennas have the same marginal
second moment, $R_{ii}=r$. In that case, it equals $(\Nt-1)r\Ib/\Np$, and the
ensemble-averaged MF second moment shares an eigenbasis with $\bm R$. For
unequal marginal powers, this eigenvector preservation is not guaranteed.
Moreover, the ensemble result does not establish preservation for an individual
pilot realization or after nonlinear unit-RMS normalization. The exact formulas
apply to unconditioned QPSK ensemble, conditioning pilot generation on full
rank needs separate analysis.

\subsection{Expert-Selection Network and Inference}
ESN uses a convolutional encoder with a $3\times3$ kernel followed by three
residual blocks with channel widths $64$, $128$, and $128$. Each block uses
GroupNorm and GELU, with squeeze-and-excitation channel attention. The blocks
downsample the $64\times16$ input to $8\times2$. Adaptive average pooling
produces a 128-dimensional feature, which is passed through a 128-unit
GELU layer, dropout ($p=0.2$), and a four-class linear output layer. For the
LS and MF inputs, the network has 627,180 parameters.

ESN receives $\bm X_n$ = $\bm m_{MF}$ or $\bm m_{LS}$.
We stack its real and imaginary components
along the channel dimension and apply RMS normalization.
For a mini-batch of size $B$, training minimizes
\begin{equation}
    \mathcal L(\phi)=-\frac{1}{B}\sum_{n=1}^{B}
    \log[\operatorname{softmax}(f_\phi(\bm X_n))]_{y_n}.
\end{equation}
Here, $f_\phi$ denotes the selector, $\phi$ its trainable parameters,
and $y_n$ the environment label of observation $n$.
The expert parameters remain frozen during selector training. At inference, $\hat e=\argmax_e[f_\phi(\bm X_n)]_e$ activates corresponding estimator.

\section{Experimental Setup}
\subsection{Dataset}
We evaluate on a point-to-point MIMO system with $\Nt=64$, $\Nr=16$, and $\Np=64$ with random nonorthogonal QPSK pilots at unit pilot density using CDL-\{A, B, C, D\}
channel profiles specified in 3GPP channel model~\cite{3gpp38901}.
Uniform linear array antennas operating at a carrier frequency = 40 GHz, with element spacing $\lambda /2$ are deployed.
The nominal SNR grid is $\{-10,-5,0,5,10,15,20,25\}$\,dB. We additionally evaluate at $-7.5$ and $-2.5$\,dB to extend evaluation at intermediate values in low SNR region.
At each SNR, the held-out test set contains 200 CDL-A samples and
100 samples from each of CDL-\{B, C, D\}, yielding
500 test samples.

\subsection{Training}
ESN is trained for 40 epochs with batch size = $256$, using AdamW with a learning rate of $10^{-3}$, weight decay = $10^{-4}$, and a cosine-annealing learning-rate schedule.

\subsection{Baselines and Expert Backbones}
We compare ESN with the routers from two mixture-of-expert (MoE)-based channel-estimation frameworks: MoE-CE~\cite{moece2025} and PP-MoE~\cite{ppmoe2026}. For each selector, we evaluate both LS and MF as input representations.
Each router selects 1 of 4 frozen
CDL environment-specific expert backbones, and the selection remains fixed throughout channel estimation.

{To assess how expert selection affects classification accuracy and resulting channel estimation performance across different expert backbones, we evaluate
three state-of-the-art expert methods: Flow Matching (FM)~\cite{zhang2026fm},
Flow Matching Lite (FM-Lite)~\cite{zhang2026fm}, and Diffusion~\cite{zhou2025}. 
For fair comparison, all selectors use identical frozen experts for each backbone.} 

\subsection{Evaluation Metrics}
Expert selection is evaluated using classification accuracy, defined as the fraction of test samples assigned to the correct propagation
environment. Channel-estimation performance is measured using Normalized Mean Square Error (NMSE).
Higher accuracy indicates more reliable environment selection. Lower NMSE indicates more accurate channel estimation.

\section{Results}
\subsection{Effect of the Input Representation on Expert Selection}
Table~\ref{tab:routing_acc} compares the top-1 expert-selection accuracy of
ESN, PP-MoE, and MoE-CE router using LS and MF features.
MF provides substantial gains for both supervised selectors at low SNR.
At $-10$\,dB, ESN accuracy increases from 0.532 with LS to 0.998 with MF,
a gain of 46.6 percentage points. The PP-MoE router exhibits a similar
improvement, from 0.482 to 0.998, corresponding to 51.6 percentage points.
Both MF-based selectors achieve an accuracy of 1.000 at every other SNR
reported in the table.
\begin{table}[b] 
\centering
\caption{Top-1 expert-selection accuracy using LS and MF features. \textbf{Bold} = best/ties, \underline{underline} = second-best.}
\label{tab:routing_acc}
\begin{tabular}{c cc | cc | cc}
\toprule
\textit{Network} & \multicolumn{2}{c|}{MoE-CE} & \multicolumn{2}{c|}{PP-MoE} & \multicolumn{2}{c}{ESN} \\
\cmidrule(lr){2-3} \cmidrule(lr){4-5} \cmidrule(lr){6-7}
\textit{Feature} & LS & MF & LS & MF & LS & MF \\
\midrule
$-10$ dB & \underline{0.196} & \textbf{0.288} & \underline{0.482} & \textbf{0.998} & \underline{0.532} & \textbf{0.998} \\
$-7.5$ dB & \underline{0.202} & \textbf{0.440} & \underline{0.530} & \textbf{1.000} & \underline{0.600} & \textbf{1.000} \\
$-5$ dB & \underline{0.202} & \textbf{0.568} & \underline{0.680} & \textbf{1.000} & \underline{0.728} & \textbf{1.000} \\
$-2.5$ dB & \underline{0.200} & \textbf{0.614} & \underline{0.776} & \textbf{1.000} & \underline{0.816} & \textbf{1.000} \\
$0$ dB  & \underline{0.208} & \textbf{0.638} & \underline{0.898} & \textbf{1.000} & \underline{0.894} & \textbf{1.000} \\
$5$ dB  & \underline{0.220} & \textbf{0.696} & \underline{0.964} & \textbf{1.000} & \underline{0.980} & \textbf{1.000} \\
$10$ dB & \underline{0.326} & \textbf{0.712} & \underline{0.990} & \textbf{1.000} & \underline{0.992} & \textbf{1.000} \\
$15$ dB & \underline{0.538} & \textbf{0.720} & \textbf{1.000} & \textbf{1.000} & \underline{0.998} & \textbf{1.000} \\ 
$20$ dB & \underline{0.692} & \textbf{0.718} & \textbf{1.000} & \textbf{1.000} & \underline{0.998} & \textbf{1.000} \\ 
$25$ dB & \textbf{0.758} & \underline{0.718} & \textbf{1.000} & \textbf{1.000} & \textbf{1.000} & \textbf{1.000} \\
\bottomrule
\end{tabular}
\end{table}
The gains observed with both ESN and PP-MoE indicate that the benefit of
MF is not confined to a single selector architecture. These results support
the use of MF as a practical routing representation under the evaluated
configurations. The contribution lies in the representation supplied to the
selector, rather than in a new CNN architecture.

MoE-CE router exhibits a different trend. With its model
capacity unchanged, replacing LS with MF increases accuracy from 0.196 to
0.288 at $-10$\,dB and from 0.208 to 0.638 at $0$\,dB. However, its
MF-based accuracy plateaus near 0.72 at high SNR, and LS achieves higher
accuracy at $25$\,dB.

\subsection{Impact of Expert Selection on Channel Estimation}
\begin{figure*}[t]
\centering
\includegraphics[width=0.245\textwidth]{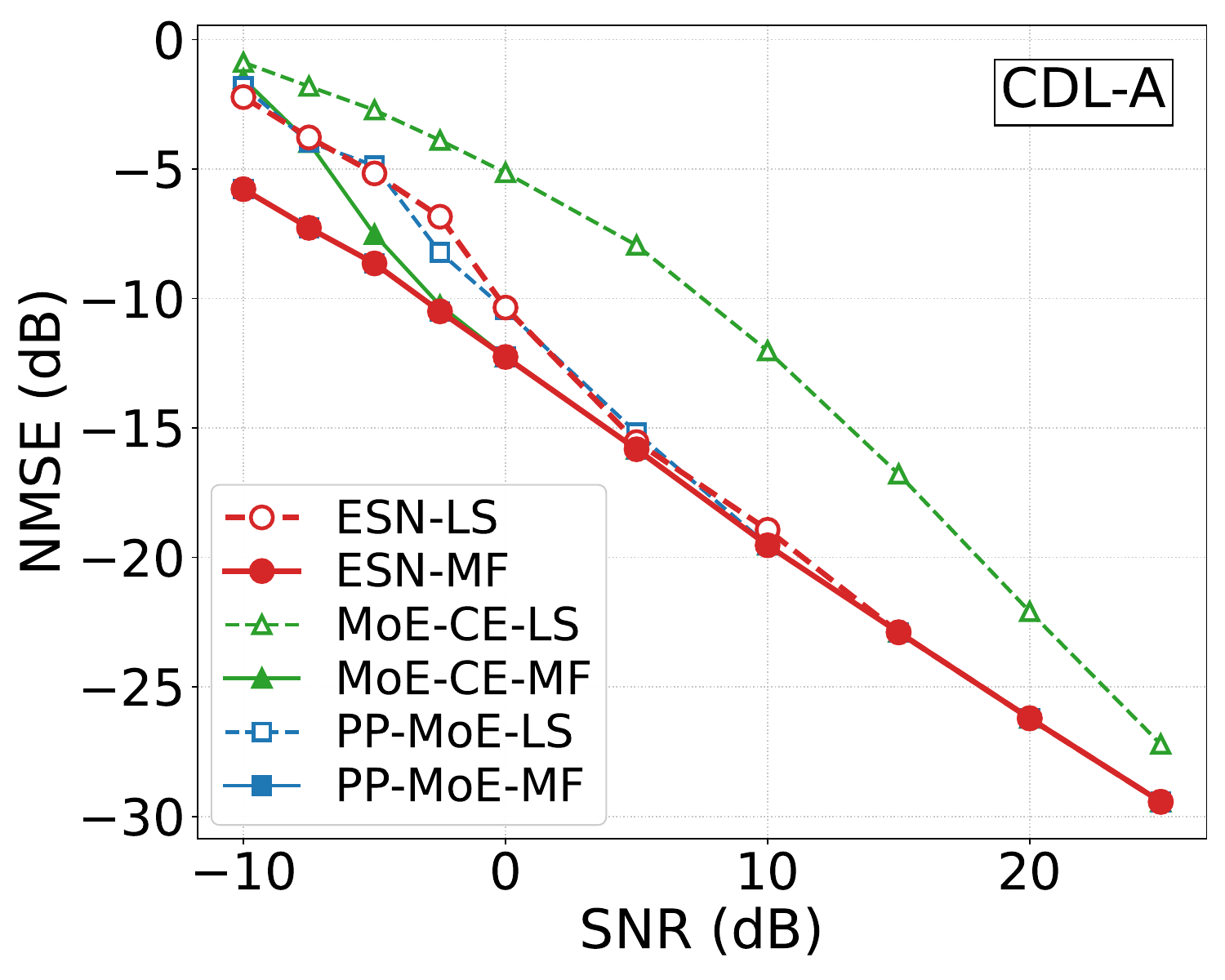}\hfill
\includegraphics[width=0.245\textwidth]{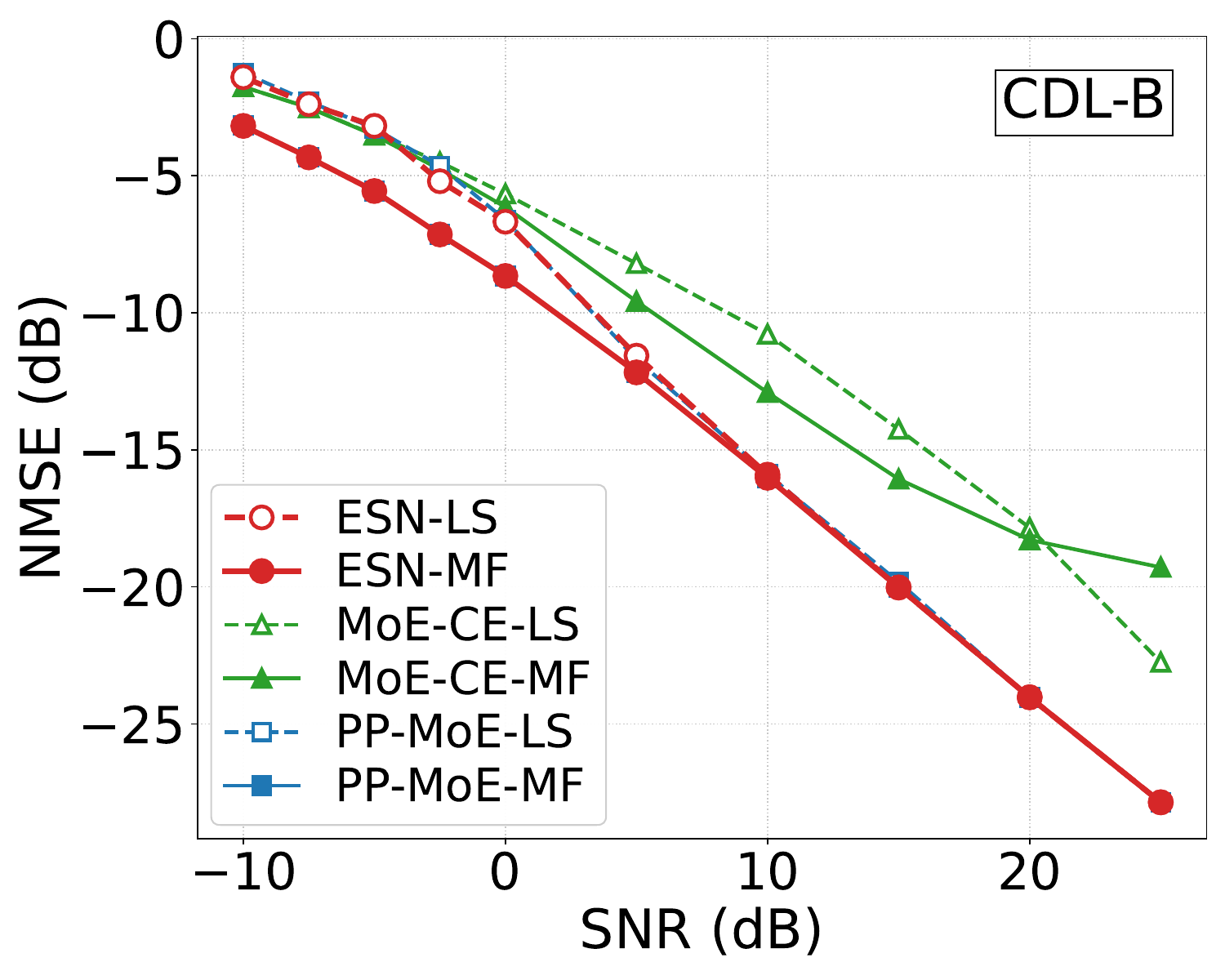}\hfill
\includegraphics[width=0.245\textwidth]{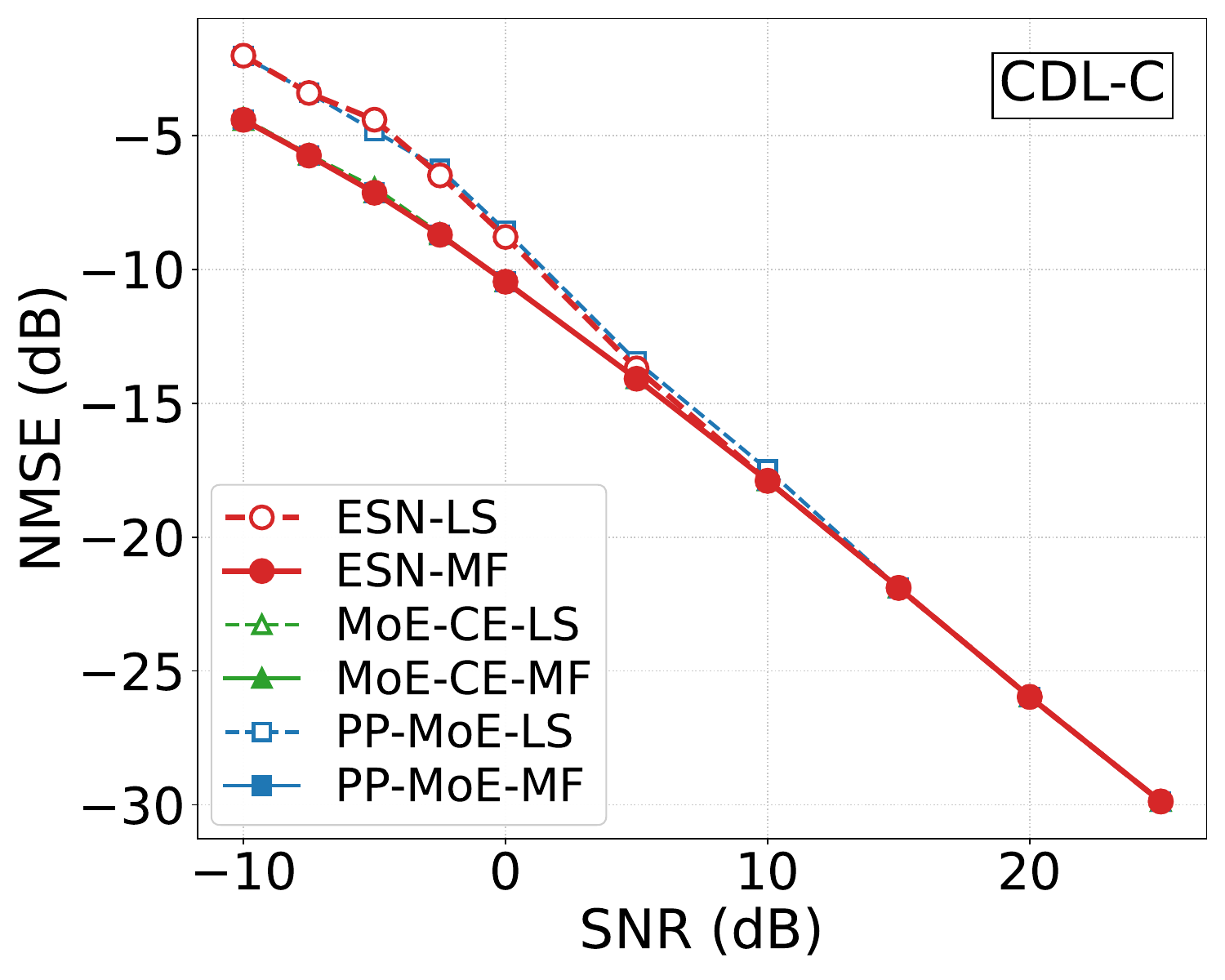}\hfill
\includegraphics[width=0.245\textwidth]{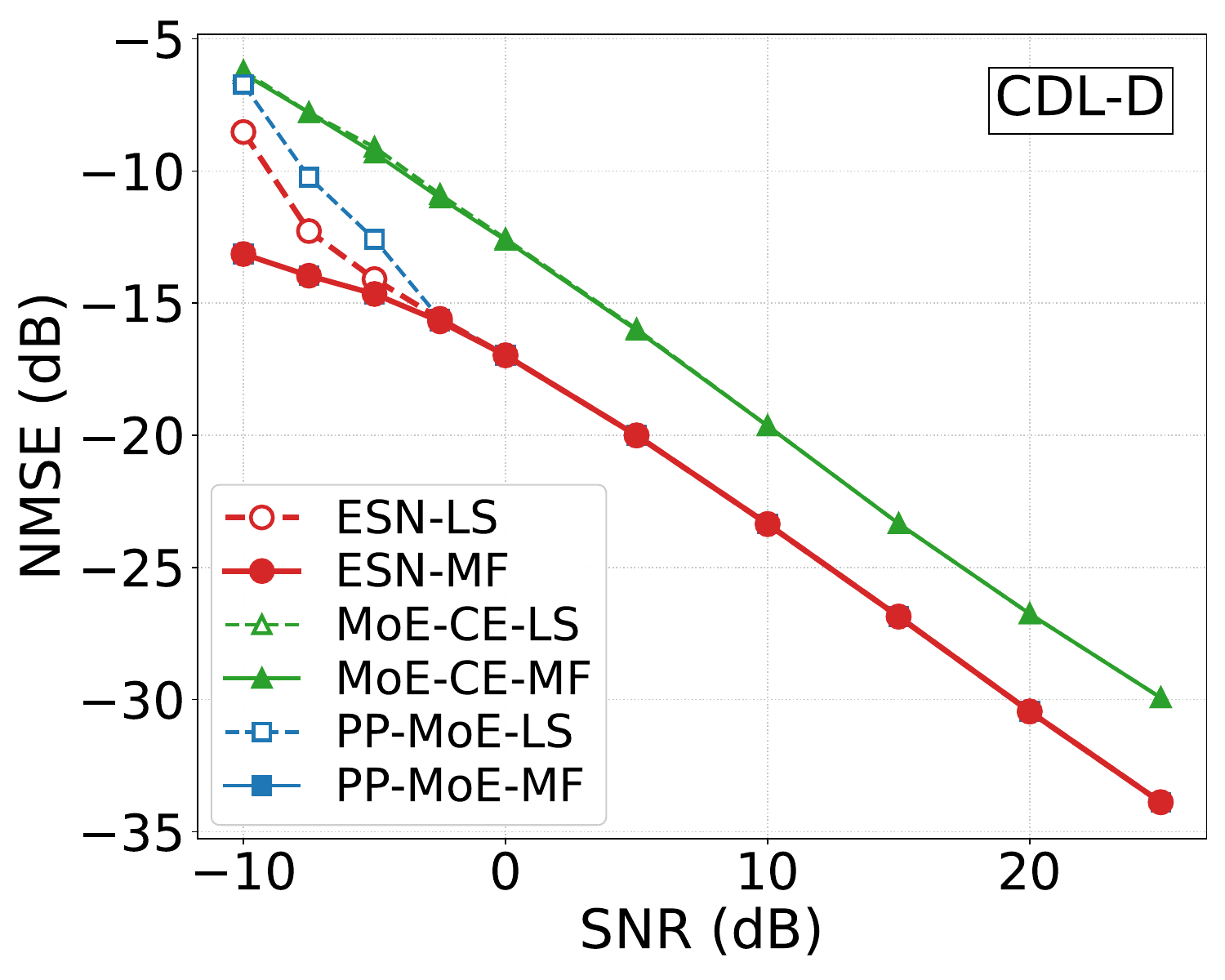}
\caption{Channel-estimation NMSE vs SNR for CDL-A/B/C/D using different routing selectors with LS or MF representation.}
\label{fig:nmse_vs_snr}
\end{figure*}

Figure~\ref{fig:nmse_vs_snr} compares NMSE across the
CDL-\{A, B, C, D\} environments using flow-matching-based experts.
The expert trained on the matching environment achieves the lowest reported
NMSE, supporting the use of environment-specific experts.

The high selection accuracy obtained with MF yields estimation
performance close to the environment-label oracle, which selects the expert
associated with the true propagation environment. Across the evaluated
environment--SNR combinations, the absolute NMSE difference from this oracle
is at most 0.027\,dB for ESN-MF and 0.041\,dB for PP-MoE-MF.

The estimation benefit is most visible at low SNR. At $-10$\,dB for CDL-A, replacing ESN-LS with ESN-MF reduces NMSE from $-2.22$ to
$-5.78$\,dB, an improvement of 3.56\,dB. As SNR increases, LS-based
selection becomes more reliable, and the estimation gap between LS and MF generally narrows.
This trend links the classification gains to more reliable activation of the environment-matched expert.

Persistent selection errors can nevertheless limit estimation even at
high SNR. For CDL-B at $25$\,dB, the transferred MoE-CE router with MF
features yields an NMSE of $-19.29$\,dB, compared with $-27.86$\,dB for
the environment-label oracle, leaving a gap of 8.57\,dB. This shows the importance of reliable selection in realizing the performance of the expert bank.

\subsection{Performance across Expert Backbones}
Table~\ref{tab:nmse_backbone} compares ESN-based selection with FM,
FM-Lite, and diffusion experts. MF reduces NMSE for all three backbones at
the reported SNRs below $15$\,dB. At $-10$\,dB, the reductions relative
to LS are approximately 2.58\,dB for FM, 2.40\,dB for FM-Lite, and
0.34\,dB for diffusion. The different gains show that the estimation
benefit of changing the selector input depends on the downstream expert
bank; a classification improvement need not yield the same NMSE reduction
for every backbone.

The relative performance of the backbones also changes with SNR. With MF
selection, diffusion achieves the lowest NMSE at $-10$ and $-5$\,dB,
whereas both flow-based backbones outperform diffusion from $0$\,dB
onward. At $25$\,dB, FM achieves $-29.77$\,dB, followed by FM-Lite at
$-29.33$\,dB and diffusion at $-28.06$\,dB. Accurate selection and expert
estimation quality therefore play complementary roles: the selector
identifies a suitable specialist, while the selected backbone determines
the resulting estimation performance.

From $15$\,dB onward, LS and MF yield identical NMSE values at the
reported precision for each backbone.
The results show the benefit of MF-based selection is in the low-to-moderate-SNR regime, where LS-based environment identification is less reliable.

\begin{table}[t]
\centering
\caption{NMSE (dB) performance with ESN across three channel estimators. Rows indicate nominal SNR (dB).
}
\label{tab:nmse_backbone}
{\setlength{\arrayrulewidth}{\lightrulewidth}
\small
\setlength{\tabcolsep}{4pt}
\begin{tabular}{c cc  cc  cc}
\toprule
\textit{Backbone} & \multicolumn{2}{c}{FM} & \multicolumn{2}{c}{FM-Lite} & \multicolumn{2}{c}{Diffusion} \\
\cmidrule(lr){2-3} \cmidrule(lr){4-5} \cmidrule(lr){6-7}
\textit{Feature} & LS & MF & LS & MF & LS & MF \\
\midrule
-10 & \underline{-2.81}  & \textbf{-5.39}  & \underline{-3.05}  & \textbf{-5.45}  & \underline{-10.33} & \textbf{-10.67} \\
-7.5 & \underline{-4.23}  & \textbf{-6.66}  & \underline{-4.07}  & \textbf{-6.70}  & \underline{-10.16} & \textbf{-10.47} \\
-5  & \underline{-5.28}  & \textbf{-7.94}  & \underline{-5.54}  & \textbf{-8.05}  & \underline{-10.22} & \textbf{-10.45} \\
-2.5 & \underline{-7.21}  & \textbf{-9.55}  & \underline{-7.73}  & \textbf{-9.58}  & \underline{-10.45} & \textbf{-10.63} \\
0   & \underline{-9.40}  & \textbf{-11.17} & \underline{-9.66}  & \textbf{-11.21} & \underline{-10.70} & \textbf{-10.82} \\
5   & \underline{-14.25} & \textbf{-14.69} & \underline{-14.27} & \textbf{-14.67} & \underline{-12.38} & \textbf{-12.41} \\
10  & \underline{-18.29} & \textbf{-18.46} & \underline{-18.15} & \textbf{-18.27} & \underline{-15.96} & \textbf{-15.97} \\
15  & \textbf{-22.29} & \textbf{-22.29} & \textbf{-22.00} & \textbf{-22.00} & \textbf{-19.91} & \textbf{-19.91} \\
20  & \textbf{-26.12} & \textbf{-26.12} & \textbf{-25.79} & \textbf{-25.79} & \textbf{-23.95} & \textbf{-23.95} \\
25  & \textbf{-29.77} & \textbf{-29.77} & \textbf{-29.33} & \textbf{-29.33} & \textbf{-28.06} & \textbf{-28.06} \\
\bottomrule
\end{tabular}}
\end{table}

\section{Conclusion}

\textcolor{black}{We proposed an MF representation for expert-selection in adaptive MIMO channel estimation across diverse propagation environments. By avoiding pilot-matrix inversion, MF mitigates inversion-induced noise amplification while preserving structured cross-talk that can be exploited for environment identification. The selector identifies the propagation environment from noisy pilot observations and selects the corresponding expert model for channel estimation. In the evaluated MoE-based approaches, MF-based routing reduced NMSE and achieved performance close to that of ground-truth environment-label routing. These results support MF as an effective input representation for environment-aware expert selection. Extending the framework to unseen environments or scenarios without a suitable expert remains an important direction for future work.}

\bibliographystyle{IEEEtran}
\bibliography{references}

\begin{thebibliography}{10}
\providecommand{\url}[1]{#1}
\csname url@samestyle\endcsname
\providecommand{\newblock}{\relax}
\providecommand{\bibinfo}[2]{#2}
\providecommand{\BIBentrySTDinterwordspacing}{\spaceskip=0pt\relax}
\providecommand{\BIBentryALTinterwordstretchfactor}{4}
\providecommand{\BIBentryALTinterwordspacing}{\spaceskip=\fontdimen2\font plus
\BIBentryALTinterwordstretchfactor\fontdimen3\font minus
  \fontdimen4\font\relax}
\providecommand{\BIBforeignlanguage}[2]{{%
\expandafter\ifx\csname l@#1\endcsname\relax
\typeout{** WARNING: IEEEtran.bst: No hyphenation pattern has been}%
\typeout{** loaded for the language `#1'. Using the pattern for}%
\typeout{** the default language instead.}%
\else
\language=\csname l@#1\endcsname
\fi
#2}}
\providecommand{\BIBdecl}{\relax}
\BIBdecl

\bibitem{moece2025}
T.~Li, Y.~Xin, and J.~C. Zhang, ``{MoE-CE}: Enhancing generalization for deep
  learning based channel estimation via a mixture-of-experts framework,'' in
  \emph{ICML 2025 Workshop on Machine Learning for Wireless Communication and
  Networks (ML4Wireless)}, 2025.

\bibitem{ppmoe2026}
X.~Yuan, Y.~Lin, R.~Zhang, N.~Zhang, S.~Wang, D.~Niyato, and C.~Li, ``{PP-MoE}:
  A physics-prioritized mixture of experts scheme for adaptive channel
  estimation,'' \emph{IEEE Transactions on Wireless Communications}, vol.~25,
  pp. 13\,654--13\,668, 2026.

\bibitem{song2026asr}
J.~Song, F.~Zhang, R.~Li, and T.~Shen, ``Scenario-aware soft-routed distributed
  channel estimation for {RIS}-assisted wireless communications,''
  \emph{Physical Communication}, vol.~79, p. 103315, 2026.

\bibitem{arvinte2023}
M.~Arvinte and J.~I. Tamir, ``{MIMO} channel estimation using score-based
  generative models,'' \emph{IEEE Transactions on Wireless Communications},
  vol.~22, no.~6, pp. 3698--3713, 2023.

\bibitem{zhou2025}
X.~Zhou, L.~Liang, J.~Zhang, P.~Jiang, Y.~Li, and S.~Jin, ``Generative
  diffusion models for high dimensional channel estimation,'' \emph{IEEE
  Transactions on Wireless Communications}, vol.~24, no.~7, pp. 5840--5854,
  2025.

\bibitem{fesl2024}
B.~Fesl, M.~Baur, F.~Strasser, M.~Joham, and W.~Utschick, ``Diffusion-based
  generative prior for low-complexity {MIMO} channel estimation,'' \emph{IEEE
  Wireless Communications Letters}, vol.~13, no.~12, pp. 3493--3497, 2024.

\bibitem{zhang2026fm}
Y.~Zhang and Q.-U.-A. Nadeem, ``Channel estimation in {MIMO} systems using flow
  matching models,'' in \emph{ICC 2026 - IEEE International Conference on
  Communications}, Glasgow, United Kingdom, 2026, pp. 1--6.

\bibitem{jiang2026rcflow}
Z.~Jiang, F.~Zhu, C.~Huang, R.~Jin, Z.~Yang, X.~Chen, Z.~Zhang, and M.~Debbah,
  ``Recursive flow: A generative framework for mimo channel estimation,''
  \emph{IEEE Transactions on Wireless Communications}, vol.~25, pp.
  22\,653--22\,668, 2026.

\bibitem{jiang2026moedm}
\BIBentryALTinterwordspacing
Z.~Jiang, J.~Fang, B.~Ning, H.~Li, and Y.-C. Liang, ``{Mixture-of-Experts}
  diffusion models for adaptive massive {MIMO} channel estimation via
  variational bayesian inference,'' 2026. [Online]. Available:
  \url{https://arxiv.org/abs/2605.18325}
\BIBentrySTDinterwordspacing

\bibitem{fan2026multice}
\BIBentryALTinterwordspacing
X.~Fan, X.~Zhou, L.~Liang, X.~Li, and S.~Jin, ``Improving channel estimation
  via multimodal diffusion models with flow matching,'' 2026. [Online].
  Available: \url{https://arxiv.org/abs/2603.13440}
\BIBentrySTDinterwordspacing

\bibitem{3gpp38901}
{3GPP}, ``Study on channel model for frequencies from 0.5 to 100 {GHz},'' 3rd
  Generation Partnership Project, Tech. Rep. TR 38.901, Apr. 2022.

\end{thebibliography}
\end{document}